\RequirePackage{xcolor}
\documentclass[journal,twoside,web]{ieeecolor}
\usepackage{generic}

\providecommand{\refname}{References}
\usepackage{etoolbox}
\patchcmd{\thebibliography}{\itemsep 0pt plus pt\relax}
  {\itemsep 0pt\relax}{}{}

\usepackage{cite}
\usepackage{amsmath,amssymb,amsfonts}
\usepackage{graphicx}
\usepackage{booktabs}
\usepackage{tikz}
\usetikzlibrary{arrows.meta,positioning}
\usepackage{hyperref}
\hypersetup{hidelinks}
\newcommand{\ours}{VLPolypSeg}

\begin{document}

\title{VLPolypSeg: Video-Level Weakly Supervised Polyp Segmentation in Colonoscopy Videos}

\author{Minjae~Jo, Giseong~Hwang, Yeonghyeon~Park, Kyeonghun~Kim,\\
Donghoon~Han, Seoyeon~Han, Haneul~Kim, Sumin~Jang,\\
Pa~Hong, Ken~Ying-Kai~Liao, Hyuk-Jae~Lee, and~\mbox{Nam-Joon~Kim}\endgraf%
\thanks{Minjae Jo and Giseong Hwang contributed equally to this work.
\textit{(Corresponding author: Nam-Joon Kim.)}}%
\thanks{Minjae Jo, Donghoon Han, Seoyeon Han, Sumin Jang,
Hyuk-Jae Lee, and Nam-Joon Kim are with Seoul National University,
Seoul 08826, Republic of Korea
(e-mail: \nolinkurl{whalswo0503@snu.ac.kr};
\nolinkurl{leukinii@snu.ac.kr};
\nolinkurl{ss_stella@snu.ac.kr};
\nolinkurl{jsm0612@snu.ac.kr};
\nolinkurl{hyukjae@snu.ac.kr};
\nolinkurl{knj01@snu.ac.kr}).}%
\thanks{Giseong Hwang is with the Department of Internet of Things,
Soonchunhyang University, Asan 31538, Republic of Korea
(e-mail: \nolinkurl{hwanggiseong@sch.ac.kr}).}%
\thanks{Yeonghyeon Park is with Kyungpook National University,
Daegu 41566, Republic of Korea
(e-mail: \nolinkurl{yeonghyeon05@knu.ac.kr}).}%
\thanks{Kyeonghun Kim is with OUTTA,
Seoul 08826, Republic of Korea
(e-mail: \nolinkurl{kyeonghun.kim@outta.ai}).}%
\thanks{Haneul Kim is with Chung-Ang University,
Seoul 06974, Republic of Korea
(e-mail: \nolinkurl{kimhn126@cau.ac.kr}).}%
\thanks{Pa Hong is with Samsung Changwon Hospital,
Changwon 51353, Republic of Korea
(e-mail: \nolinkurl{papa.hong@samsung.com}).}%
\thanks{Ken Ying-Kai Liao is with NVIDIA AI Technology Center,
Taipei, Taiwan
(e-mail: \nolinkurl{kenyingkail@nvidia.com}).}%
}


\maketitle

\begin{abstract}
Learning polyp segmentation from recording-level labels involves temporal ambiguity regarding lesion presence and spatial ambiguity regarding lesion location and extent. We propose VLPolypSeg, a weakly supervised framework that learns spatiotemporal lesion evidence from frozen MedSAM2 features through top-$k$ multiple-instance learning. Class-agnostic object proposals and polyp-free recordings provide auxiliary spatial supervision, while proposal-derived teacher masks guide mask decoder adaptation. During inference, evidence-guided seed selection, bidirectional temporal propagation, and evidence gating generate segmentation masks. Task-specific spatial annotations are excluded from parameter optimization but are used for checkpoint selection and evaluation, with some design choices informed by evaluation results. VLPolypSeg achieves Dice scores of 78.76\% on the combined SUN-SEG validation and test sets, 68.68\% on the test partition alone, and 83.03\% on CVC-ClinicDB. Ablation studies examine component contributions and the trade-off introduced by evidence gating. These results support the feasibility of video polyp segmentation using recording-level supervision during training.
\end{abstract}

\begin{IEEEkeywords}
Colonoscopy, medical image segmentation,
multiple-instance learning, video segmentation,
weakly supervised learning.
\end{IEEEkeywords}

\section{Introduction}
\label{sec:introduction}

\IEEEPARstart{C}{olonoscopy} plays an important role in the detection
and removal of colorectal polyps, and polypectomy is associated with
reduced colorectal cancer mortality \cite{polypectomy}. Nevertheless,
some lesions remain undetected during colonoscopic examinations.
A meta-analysis of tandem colonoscopy studies reported a pooled
adenoma miss rate of approximately 26\% \cite{missrate}.
Computer-assisted analysis of colonoscopy videos may support lesion
localization, while polyp segmentation provides pixel-level
delineation of lesion boundaries beyond simple detection or
bounding-box localization.

Most existing video polyp segmentation methods rely on pixel-level
mask annotations for individual frames. Although datasets such as
SUN-SEG provide such annotations for model development and evaluation
\cite{sunseg}, constructing accurate masks for additional recordings
requires substantial expert effort. In contrast, recording-level
labels are less costly to obtain, as they indicate only whether a
polyp appears somewhere in a video. However, learning segmentation
from such weak supervision involves two fundamental challenges.
First, a polyp may appear in only a subset of frames within a
positive recording, introducing \emph{temporal ambiguity} regarding
when the lesion is present. Second, even when a lesion-bearing frame
is identified, its precise location and extent remain unknown,
resulting in \emph{spatial ambiguity}. Addressing these challenges
requires identifying lesion-related evidence across both temporal
and spatial dimensions.

Existing weakly supervised video localization methods have explored
classification-derived class activation maps (CAMs) to estimate
object locations and refine them with cross-frame cues
\cite{tcam,colocam}.
However, these cues may be unreliable in colonoscopy videos because
of camera motion, tissue deformation, specular reflections, and
limited contrast between lesions and surrounding tissue
\cite{sunseg}. Furthermore, CAMs tend to emphasize the most
discriminative regions for classification rather than the complete
extent of a lesion \cite{zhou2016cam,singh2017hide}.
Polyp-specific approaches have also combined weak supervision with
promptable segmentation models \cite{cbnet,wspolypnet},
demonstrating the potential of combining weak supervisory signals
with pretrained segmentation models. Building on this direction, we propose learning sparse
lesion evidence by jointly considering spatial features across
sampled frames of a recording.

MedSAM and MedSAM2 can generate detailed segmentation masks from
prompts \cite{medsam,medsam2}, but recording-level labels alone
do not establish whether a proposed object corresponds to a polyp.
We therefore treat MedSAM2-generated object proposals as
class-agnostic hypotheses that provide auxiliary spatial
supervision, rather than as verified polyp annotations.
Negative recordings offer complementary information: because
they contain no polyps, their sampled locations can be supervised
as background. Furthermore, object-like structures detected in
negative recordings can serve as confusers that might otherwise
be mistaken for polyps. Together, these sources provide
additional spatial learning signals that complement
recording-level supervision.

In this work, we propose VLPolypSeg, a weakly supervised framework
for video polyp segmentation that combines recording-level labels
with pretrained MedSAM2 features. The proposed framework consists
of three main components:

\begin{itemize}
    \item \textbf{Sparse spatiotemporal evidence learning:}
    We construct a multiple-instance learning (MIL) bag from
    spatial feature cells across all sampled frames of a recording.
    An evidence head operates on frozen MedSAM2 features and
    employs top-$k$ pooling to learn sparse lesion-related
    evidence across space and time.

    \item \textbf{Proposal-based spatial supervision and decoder
    adaptation:}
    We exploit class-agnostic MedSAM2 object proposals and dense
    background information from negative recordings as auxiliary
    supervision. The mask decoder is further adapted using
    proposal-derived teacher masks to improve mask prediction
    from point prompts.

    \item \textbf{Evidence-guided temporal segmentation:}
    Learned evidence guides the selection of seed frames and
    point prompts for bidirectional mask propagation.
    Recording- and frame-level evidence gates are subsequently
    applied to suppress potentially incorrect predictions
    in regions without sufficient lesion evidence.
\end{itemize}

VLPolypSeg excludes task-specific bounding-box and pixel-level
mask annotations from parameter optimization, but uses them for
checkpoint selection and evaluation, with some design choices
informed by evaluation results.
By integrating recording-level supervision with pretrained
segmentation models, this study investigates the feasibility
of learning video polyp segmentation while mitigating temporal
and spatial ambiguity without task-specific spatial annotations
during optimization.
\section{Related Work}
\label{sec:related}

\subsection{Video Polyp Segmentation}

Existing polyp segmentation methods have predominantly relied on
pixel-level mask annotations to learn lesion locations and boundaries.
Among image-based approaches, PraNet~\cite{fan2020pranet} employs
reverse attention to progressively recover missed regions and
refine segmentation boundaries. Video-based methods further exploit
temporal information. PNS+~\cite{sunseg} integrates features
from an anchor frame and neighboring frames through progressively
normalized self-attention. In addition, SUN-SEG~\cite{sunseg}
provides a large-scale video polyp segmentation benchmark with
frame-level mask annotations, facilitating the development and
evaluation of image- and video-based methods.

Supervised approaches such as PraNet and PNS+ optimize segmentation
models using detailed spatial annotations. In contrast, \ours{}
uses recording-level labels as the only task-specific human
annotations during parameter optimization, while leveraging
spatial information obtained from a pretrained segmentation model
as auxiliary supervision. This formulation investigates the
feasibility of reducing dependence on manually annotated
frame-level masks during training.

\subsection{Weakly Supervised Video Object Localization}

Weakly supervised video object localization aims to estimate
object locations using only video-level category labels.
A common approach is to extract spatial localization cues
from class activation maps (CAMs) generated by classification
networks. TCAM~\cite{tcam} improves localization by aggregating
CAMs across neighboring frames, whereas CoLo-CAM~\cite{colocam}
exploits cross-frame color consistency to encourage coherent
object localization.

Recent studies have also incorporated pretrained models and
knowledge distillation to improve weakly supervised localization.
TrCAM-V~\cite{murtaza2024trcamv} trains a transformer-based
localization head using pseudo-labels generated by a pretrained
CLIP model. VDST-Net~\cite{liao2025vdstnet} employs
teacher--student knowledge distillation to disentangle
spatiotemporal information for CAM-based object localization
and segmentation in surgical videos.

These studies demonstrate that spatial localization cues can
be learned from video-level supervision. However, localization
cues derived from classification activations or auxiliary
models do not necessarily delineate the complete extent of
an object. To address this limitation, \ours{} combines
recording-level lesion evidence with class-agnostic object
proposals to construct auxiliary spatial supervision.

\subsection{Promptable Foundation Models in Weakly Supervised Learning}

SAM~\cite{kirillov2023sam} is a general-purpose segmentation
model that generates object masks from prompts such as points
and bounding boxes. SAM~2~\cite{ravi2024sam2} extends
promptable segmentation to videos through memory-based
temporal propagation. In medical imaging,
MedSAM~\cite{medsam} adapts SAM for medical image
segmentation, while MedSAM2~\cite{medsam2} builds upon
SAM~2 to support promptable segmentation of 3D medical
images and videos. However, these models are fundamentally
class-agnostic: a prompt specifies the region to be
segmented but does not establish whether the selected
object belongs to a particular target class. Consequently,
additional localization or classification signals are
needed for class-specific segmentation under weak supervision.

Previous weakly supervised polyp studies have explored
combining classification-based localization with promptable
segmentation. CBNet~\cite{cbnet} integrates an image
classifier with SAM for polyp detection using image-level
labels. WSPolypNet~\cite{wspolypnet} derives point prompts
from multi-view CAMs generated by a 3D CNN and employs
MedSAM2 for mask refinement and temporal propagation.
Both approaches connect classifier-derived localization
cues to promptable segmentation.

Unlike CAM-based localization, \ours{} trains a dense
evidence head on frozen MedSAM2 features and employs
multiple-instance learning to associate recording-level
supervision with spatiotemporal lesion evidence. Moreover,
class-agnostic MedSAM2 proposals provide auxiliary spatial
targets, while negative recordings supply dense background
supervision and object-like confusers. The mask decoder is
further adapted using proposal-derived teacher masks,
distinguishing the proposed framework from approaches
that primarily rely on pretrained promptable segmentation.

In this work, weak supervision refers specifically to
the supervision available for the target polyp segmentation
task. Task-specific bounding-box and pixel-level mask
annotations are excluded from parameter optimization,
although the pretrained MedSAM2 model was originally
trained using spatial annotations from external datasets.

\subsection{Multiple-Instance Learning and Sparse Evidence Pooling}

Multiple-instance learning (MIL) learns from labels
assigned to bags of instances rather than to individual
instances. Attention-based MIL~\cite{ilse2018abmil}
and weakly supervised learning in computational
pathology~\cite{campanella2019} have demonstrated
the effectiveness of learning when only a subset of
instances contributes to a positive bag label.
This setting is relevant to colonoscopy recordings,
where a polyp may appear in only a small fraction
of the video frames.

In video analysis, Sultani et al.~\cite{sultani2018anomaly}
applied MIL-based ranking to anomaly detection using
video-level labels, while UntrimmedNets \cite{wang2017untrimmednets} employed the selection
of high-scoring temporal segments for weakly supervised
action recognition and detection. Beyond temporal
instance selection, VDST-Net~\cite{liao2025vdstnet}
introduced hierarchical ranked pooling over spatial
and temporal features to aggregate spatiotemporal
information. Thus, the selection of sparse
spatiotemporal evidence has also been explored
in prior weakly supervised video learning methods.

Building upon these studies, \ours{} defines a unified
spatiotemporal MIL bag consisting of spatial feature
cells from all sampled frames of a recording.
Top-$k$ pooling then aggregates a subset of cells
with the highest lesion-evidence scores to learn
recording-level predictions. This differs from
the hierarchical pooling strategy of VDST-Net,
which performs ranked aggregation over spatial
features within frames and subsequently over
temporal features across frames.

Furthermore, \ours{} combines recording-level MIL
with auxiliary spatial supervision derived from
MedSAM2 object proposals. For negative recordings,
all feature cells are supervised as background,
while proposal-defined confusers receive an
additional penalty. This design is intended to
discourage the evidence head from assigning high
lesion scores to salient non-polyp structures.

Accordingly, the distinction of \ours{} lies not
in top-$k$ pooling alone, but in its integration
of unified spatiotemporal MIL with pretrained
medical image features, proposal-based spatial
supervision, and negative-recording supervision
for weakly supervised polyp segmentation.
\section{Method}
\label{sec:method}

\subsection{Problem Formulation and Overview}
Let $V=\{I_t\}_{t=1}^{T}$ be a colonoscopy recording of $T$ sampled frames with a recording-level label $y\in\{0,1\}$, where $y=1$ indicates that a polyp appears in at least one frame. The training set contains $N$ recordings, of which $N_1$ are positive and $N_0$ are negative. The goal is to predict a binary polyp mask for every frame, with empty masks for lesion-free frames.

\begin{figure*}[!t]
\centering
\includegraphics[width=\textwidth]{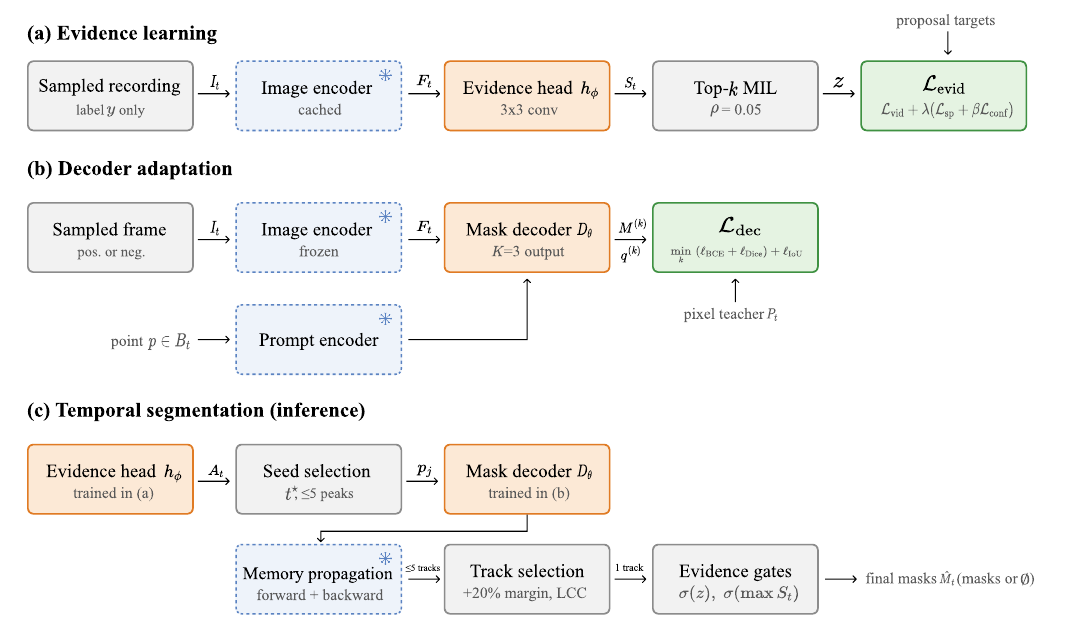}
\caption{Overview of \ours{}. (a) Recording labels train an evidence head via
top-$k$ MIL, with auxiliary targets from class-agnostic MedSAM2 proposals and
background and confuser supervision from negative recordings. (b) The mask
decoder is adapted to map points sampled from the cell teacher $B_t$ to the
pixel teacher $P_t$, both derived from class-agnostic proposals. (c) At inference, evidence peaks seed masks that are
propagated bidirectionally; the best-supported track is kept, and recording-
and frame-level gates remove masks without lesion evidence. Dashed blue:
frozen; orange: optimized; green: losses. Task-specific spatial annotations are
excluded from parameter optimization but used for checkpoint selection and
evaluation.}
\label{fig:overview}
\end{figure*}

\ours{} has three stages (Fig.~\ref{fig:overview}). An evidence head learns lesion evidence from recording labels (Section~\ref{sec:evidence_learning}). The MedSAM2 mask decoder is adapted to convert a point prompt into a mask (Section~\ref{sec:decoder_adaptation}). At inference, masks seeded from evidence peaks are propagated through the video and gated by the evidence head (Section~\ref{sec:temporal_segmentation}). Only the evidence head and the mask decoder are trained, and the MedSAM2 image encoder, prompt encoder, and memory modules remain frozen.

\subsection{Recording-Level Evidence Learning}
\label{sec:evidence_learning}

\subsubsection{Evidence Head}
Each letterboxed frame is encoded by the frozen MedSAM2 image encoder into $F_t\in\mathbb{R}^{C\times H\times W}$, where each of the $H\times W$ feature cells corresponds to a fixed input region. A single $3\times3$ convolution $h_\phi$ produces a logit map $S_t=h_\phi(F_t)\in\mathbb{R}^{H\times W}$, and $S_t(u)$ denotes the logit of cell $u$. During training, channel dropout is applied to $F_t$ with one mask shared across all frames of a recording.

\subsubsection{Top-$k$ MIL}
A positive recording may contain only a few lesion-bearing frames. Averaging over all cells would dilute their evidence, whereas max pooling would rely on a single cell. We therefore treat all $THW$ cells of a recording as one bag and average its $k$ largest logits:
\begin{equation}
\begin{aligned}
z&=\frac{1}{k}\sum_{(t,u)\in\mathcal{T}_k}S_t(u),\\
k&=\max\{1,\mathrm{round}(\rho THW)\},
\end{aligned}
\label{eq:topk}
\end{equation}
where $\mathcal{T}_k$ is the set of the $k$ highest-scoring cells and $\rho\in(0,1]$ is the pooled fraction. With $\sigma(\cdot)$ the sigmoid function, the recording loss $\mathcal{L}_{\mathrm{vid}}$ is the binary cross-entropy (BCE) between $\sigma(z)$ and $y$, with positive recordings weighted by $N_0/N_1$.

\subsubsection{Proposal Supervision}
Recording labels alone may favor the most discriminative part of a polyp over its full extent. We therefore add spatial targets from class-agnostic MedSAM2 proposals. Each training frame is prompted with a regular point grid, one point per prompt, and the masks that pass predicted-IoU, stability, and area thresholds form the accepted set $\mathcal{P}_t$ (Fig.~\ref{fig:supervision}). For $m\in\mathcal{P}_t$, let $c_m$ be its predicted IoU and $\Pi(m)$ the set of cells whose input region contains at least one pixel of $m$. In a positive recording, cells in the support $\Omega_t=\bigcup_{m\in\mathcal{P}_t}\Pi(m)$ receive the soft target $Q_t(u)=\max_{m\in\mathcal{P}_t:\,u\in\Pi(m)}c_m$. Cells outside $\Omega_t$ receive no spatial loss but remain in the MIL bag. These targets describe object extent, not lesion identity, which is learned from the recording labels.

\subsubsection{Negative Supervision and Confusers}
In positive recordings, proposals also cover non-polyp objects such as folds. In a negative recording, every location is lesion-free, so every cell is a background target with $Q_t(u)=0$. The cells covered by proposals in a negative frame, $\mathcal{C}_t=\bigcup_{m\in\mathcal{P}_t}\Pi(m)$, mark confusers, structures that MedSAM2 segments confidently but that are not polyps. They receive an additional penalty $\mathcal{L}_{\mathrm{conf}}$, the BCE toward zero averaged over confuser cells only, so that they are not outweighed by the remaining background cells. $\mathcal{L}_{\mathrm{conf}}$ is zero for positive recordings and when no confuser cell exists.

The spatial loss $\mathcal{L}_{\mathrm{sp}}$ is the BCE between $S_t(u)$ and $Q_t(u)$, averaged over all supervised cells of the recording and multiplied by $N/(2N_y)$, where $N_y$ is the number of training recordings with label $y$. Positive and negative recordings thus receive the same total weight. The evidence objective is
\begin{equation}
\mathcal{L}_{\mathrm{evid}}=\mathcal{L}_{\mathrm{vid}}+\lambda\left(\mathcal{L}_{\mathrm{sp}}+\beta\mathcal{L}_{\mathrm{conf}}\right),
\label{eq:total_loss}
\end{equation}
where $\lambda$ and $\beta$ weight the spatial and confuser terms. All targets are computed once before training.

\subsection{Decoder Adaptation}
\label{sec:decoder_adaptation}

The pretrained decoder is class-agnostic, and a point on a polyp may yield the polyp, a part of it, or an adjacent fold. We fine-tune only the mask decoder $D_\theta$, starting from its pretrained weights, to reproduce proposal-derived teacher masks from point prompts. The teachers are derived from MedSAM2 grid proposals generated with the same procedure as in Section~\ref{sec:evidence_learning} and remain fixed during training.

\subsubsection{Teacher}
\begin{figure*}[!t]
\centering
\includegraphics[width=\textwidth]{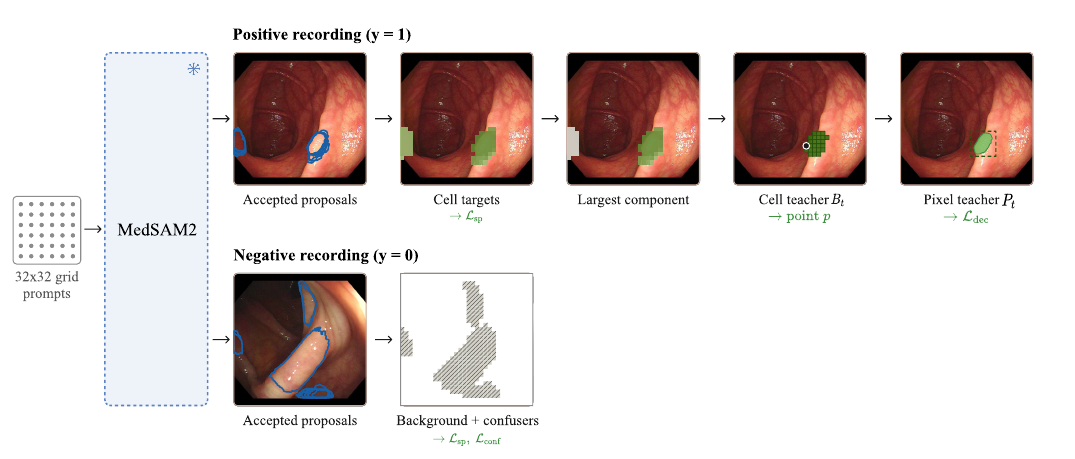}
\caption{Proposal-derived supervision using class-agnostic
MedSAM2 masks. For positive recordings, accepted proposals
define quality-weighted cell targets $Q_t$, from which
the cell teacher $B_t$ and pixel-level teacher $P_t$
are constructed. For negative recordings, all cells
receive background targets, while proposal-covered
cells form confusers $C_t$. No task-specific spatial
annotations are used during parameter optimization.}
\label{fig:supervision}
\end{figure*}

For a positive frame, let $\Omega'_t$ be the largest 8-connected component of $\Omega_t$ (Fig.~\ref{fig:supervision}). The cell teacher $B_t$ and the pixel teacher $P_t$ are
\begin{equation}
\begin{aligned}
B_t&=\Big\{u\in\Omega'_t : Q_t(u)=\max_{v\in\Omega'_t}Q_t(v)\Big\},\\
\mathcal{S}_t&=\big\{m\in\mathcal{P}_t : \Pi(m)\cap B_t\neq\varnothing,\ c_m\ge c_t^\star-\epsilon\big\},\\
P_t&=U(B_t)\cap\textstyle\bigcup_{m\in\mathcal{S}_t}m,
\end{aligned}
\label{eq:teacher}
\end{equation}
where $c_t^\star$ is the highest $c_m$ among proposals overlapping $B_t$, $\epsilon$ is a small tolerance, and $U(\cdot)$ maps cells to their pixels at the model-input resolution. $B_t$ is used to sample point prompts, and $P_t$, which keeps the pixel-level shape of the proposals that define $B_t$, is the decoder target. A teacher defined only on cells would fill a whole cell even when a proposal covers part of it, which enlarges the target. Frames with an empty $B_t$ are skipped.

\subsubsection{Training}
In a positive frame, the point prompt is the center of a cell sampled uniformly from $B_t$, so it may fall outside $P_t$ near the object boundary. A negative frame uses a point sampled uniformly over the image and an all-background $P_t$. The decoder returns $K=3$ mask logits $M^{(k)}$ and predicted IoUs $q^{(k)}$, and is trained with
\begin{equation}
\begin{split}
\mathcal{L}_{\mathrm{dec}}={}&\min_k\left[\ell_{\mathrm{BCE}}\big(M^{(k)},P_t\big)+\ell_{\mathrm{Dice}}\big(M^{(k)},P_t\big)\right]\\
&+\frac{1}{K}\sum_{k=1}^{K}\left|q^{(k)}-\mathrm{IoU}\big(\mathbf{1}[M^{(k)}>0],P_t\big)\right|,
\end{split}
\label{eq:decoder_loss}
\end{equation}
where $\ell_{\mathrm{BCE}}$ is the pixel-averaged BCE, $\ell_{\mathrm{Dice}}$ is a soft Dice loss on sigmoid probabilities and is omitted for negative frames, and the IoU of two empty masks is defined as one. As in SAM~\cite{kirillov2023sam}, only the output with the lowest mask loss is supervised, while the IoU head is trained on all three outputs. At inference, the predicted IoU selects among the outputs when the evidence region is empty (Section~\ref{sec:temporal_segmentation}).

\subsection{Evidence-Guided Temporal Segmentation}
\label{sec:temporal_segmentation}

\begin{figure*}[t]
  \centering
  \includegraphics[width=\textwidth]{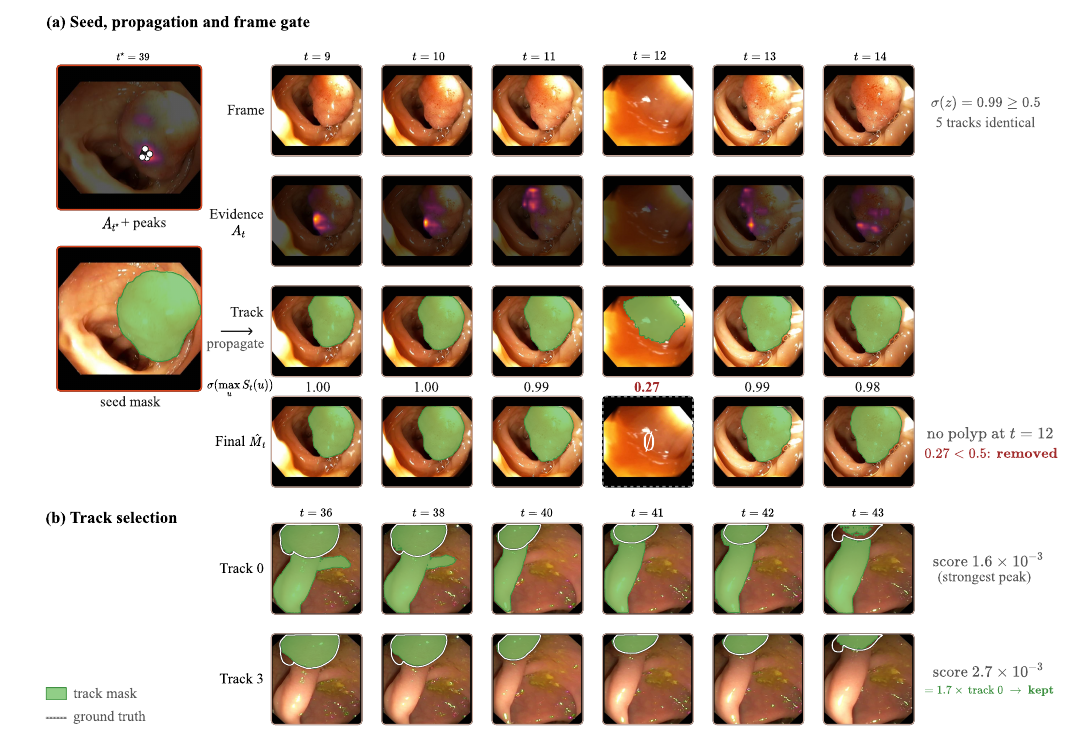}
  \caption{Evidence-guided temporal segmentation.
Only selected frames are shown.
(a) Seed selection and bidirectional propagation
followed by frame-level gating, which removes
a propagated mask on a lesion-free frame ($t=12$).
(b) Candidate-track selection, where track 3
is retained over the strongest-peak track (track 0)
based on higher accumulated evidence.
Green masks indicate predictions, and white dashed
contours indicate ground truth used only for visualization.}
  \label{fig:temporal}
\end{figure*}

Instead of prompting every frame independently, we seed a mask on the frame with the strongest evidence, propagate it through the recording, and remove masks where the evidence head finds no lesion (Fig.~\ref{fig:temporal}).

\subsubsection{Seed Frame and Points}
The evidence map and the seed frame are
\begin{equation}
\begin{aligned}
A_t&=R\left(\mathrm{softmax}_u(S_t/\tau)\odot\sigma(S_t)\right),\\
t^\star&=\arg\max_t\max_x A_t(x),
\end{aligned}
\label{eq:seed}
\end{equation}
where the softmax runs over the cells of one frame with temperature $\tau$, $R$ resamples to the input grid, and $x$ indexes pixels. The product favors regions that are both spatially concentrated and strongly activated. On $t^\star$, the min-max normalized and Gaussian-smoothed map yields up to $N_p$ peaks by non-maximum suppression. Several peaks are kept because the strongest one can lie on a confuser such as a fold (Fig.~\ref{fig:temporal}(b)).

\subsubsection{Candidate Tracks}
At each peak, the adapted decoder returns three masks. We keep the one with the highest IoU with the evidence region $\{x:A_{t^\star}(x)\ge\delta_e\}$, or the one with the highest predicted IoU when this region is empty. Each seed mask is propagated forward and backward with the frozen MedSAM2 memory modules, giving one candidate track. A track is scored by the mean of $A_t$ inside the bounding box of its mask, averaged over all frames, with zero for empty frames. The track from the strongest peak is kept unless another track exceeds its score by a relative margin $\mu$. Each frame then keeps the largest connected component of its mask.

\subsubsection{Video and Frame Gates}
Propagation can carry a mask into frames without a visible polyp. If the recording probability $\sigma(z)$ from \eqref{eq:topk} is below $\gamma$, all masks of the recording are removed. A frame mask is also removed when $\sigma(\max_u S_t(u))<\gamma$, where the maximum excludes cells in the letterbox padding (Fig.~\ref{fig:temporal}(a)). The threshold $\gamma$ is the decision boundary of the evidence head and is not tuned. Frames for which propagation produces no mask remain empty. Masks are finally mapped back to the native resolution.
\section{Experiments}
\label{sec:experiments}

\subsection{Datasets and Evaluation Protocol}
Optimization uses recording-level labels from the SUN-SEG training partition only~\cite{sunseg}. Spatial evaluation uses the SUN-SEG validation and test partitions and CVC-ClinicDB~\cite{cvcclinicdb}; LDPolypVideo~\cite{ldpolypvideo} provides a box-level localization result, and PolypGen~\cite{polypgen} serves as an additional external segmentation benchmark. Table~\ref{tab:data} summarizes the evaluation sets.

\subsubsection{SUN-SEG}
Recordings are sampled at 1~frame/s. The official training set is split at the case level into training and validation subsets in an 80:20 ratio with a fixed seed. The training subset contains 89 positive and 582 negative clips, and the validation subset contains 23 positive and 146 negative clips. The official Easy-Seen, Easy-Unseen, Hard-Seen, and Hard-Unseen sets, with 33, 86, 17, and 37 clips, form the test partition and contain no negative clips. Seen and Unseen follow the released partition definitions. We report results on the combined validation and test sets, which contain 1,189 frames with a reference mask from 196 positive clips and 734 frames from the 146 negative validation clips. The negative clips originate from three examinations.

\subsubsection{CVC-ClinicDB}
CVC-ClinicDB contains 612 annotated frames from 29 video sequences, all of which contain a polyp. Frames are grouped into sequences by their source video without mixing videos.

\subsubsection{LDPolypVideo}
LDPolypVideo provides bounding-box annotations only and is therefore used for box-level localization rather than segmentation. Its test partition contains 20,629 frames: 514 frames with at least one box, 133 box-free frames in positive videos, and 19,982 frames from 61 negative videos.

\subsubsection{PolypGen}
PolypGen~\cite{polypgen} is a multi-center polyp dataset. We use its video sequences: 23 lesion-positive sequences (2,225 frames, 1,710 with a non-empty mask and 515 without a polyp) and 23 negative-only sequences (4,275 frames), evaluated in their original order with the Dice in~(\ref{eq:dice}).

\begin{table}[!t]
\centering
\caption{Evaluation sets. Positive frames have a reference mask or box. Other frames include frames without a polyp in positive recordings and all frames of negative recordings.}
\label{tab:data}
\small
\begin{tabular}{llrr}
\toprule
Dataset & Partition & Positive & Other\\
\midrule
SUN-SEG & Validation & 140 & 734\\
 & Easy-Seen & 166 & 0\\
 & Easy-Unseen & 441 & 0\\
 & Hard-Seen & 137 & 0\\
 & Hard-Unseen & 305 & 0\\
\cmidrule(lr){2-4}
 & Total & 1,189 & 734\\
\midrule
CVC-ClinicDB & 29 sequences & 612 & 0\\
LDPolypVideo & Test (boxes) & 514 & 20,115\\
PolypGen & 23 pos. + 23 neg. seq. & 1,710 & 4,790 \\
\bottomrule
\end{tabular}
\end{table}

\paragraph{Supervision and Split Accounting}
Task-specific spatial annotations are excluded from parameter optimization. Checkpoint selection uses SUN-SEG validation masks only, and test frames are never used for checkpoint ranking. However, some component choices during development were informed by SUN-SEG test observations, and the choice of the seed procedure in Section~\ref{sec:temporal_segmentation} considered results on CVC-ClinicDB. The combined SUN-SEG score therefore includes validation frames used for selection, and the CVC-ClinicDB result is an evaluation on an external dataset rather than a fully independent held-out estimate.

\subsection{Evaluation Metrics}
For a predicted mask $\hat M$ and reference mask $M$, Dice is
\begin{equation}
\mathrm{Dice}(\hat M,M)=
\frac{2|\hat M\cap M|}{|\hat M|+|M|}.
\label{eq:dice}
\end{equation}
Dice is computed per frame and averaged over frames. For a frame with an empty reference mask, Dice is one if the prediction is empty and zero otherwise. We report Dice over all evaluated frames ($D_{\mathrm{all}}$), Dice over frames with a reference mask ($D_+$), and FP, the percentage of frames from negative recordings with a non-empty prediction. Unless stated otherwise, results use the complete pipeline including both evidence gates. Positive IoU is the IoU averaged over frames with a reference mask, and recording-level AUROC separates positive from negative recordings using $\sigma(z)$ in~(\ref{eq:topk}).

For LDPolypVideo, Box Dice applies \eqref{eq:dice} to the reference box and the predicted box, treating each box as the region it encloses. It is computed on the 514 box-annotated test frames and averaged over frames. For \ours{}, the predicted box is the bounding box of the predicted mask.

\subsection{Baselines and Comparison Conditions}
The comparison set comprises Slow R50~\cite{feichtenhofer2019slowfast}, X3D-M~\cite{feichtenhofer2020x3d}, SlowFast R50~\cite{feichtenhofer2019slowfast}, R3D-18~\cite{tran2018closer}, R(2+1)D-18~\cite{tran2018closer}, and WSPolypNet~\cite{wspolypnet}. The conventional backbones provide classification-derived localization cues, and their spatial predictions are produced by the corresponding CAM evaluation pipeline. WSPolypNet uses its multi-view prompting and MedSAM2 refinement procedure. On SUN-SEG, all methods are evaluated on the same frames with the same Dice protocol.

\subsection{Implementation Details}
\label{sec:implementation}

\subsubsection{Preprocessing and Frozen Modules}
The implementation uses the MedSAM2 \texttt{sam2.1\_hiera\_t512} configuration with a Hiera-Tiny image encoder and seven memory slots. Recordings are sampled at 1~frame/s and letterboxed to $512\times512$ pixels. The image features have $C=256$ channels and $H=W=32$ spatial cells, so each cell corresponds to a $16\times16$ input region. Embeddings and proposal-derived targets are precomputed and cached.

\subsubsection{Evidence Optimization}
The evidence head is trained for 50 epochs using AdamW, an initial learning rate of $10^{-3}$, weight decay of $10^{-2}$, and a cosine learning-rate schedule. One complete sampled recording forms the MIL bag for each iteration. The shared channel-dropout probability is $p=0.1$, and the top-$k$ ratio is $\rho=0.05$. Proposals are generated using a $32\times32$ point grid. Acceptance requires a predicted IoU of at least 0.8, stability of at least 0.7 using mask-logit offsets of $\pm1$, and an area of at most 50\% of the frame. The evidence loss uses $\lambda=2$ and $\beta=0.5$.

\subsubsection{Decoder Optimization}
The decoder is adapted separately for 20 epochs with AdamW, a learning rate of $10^{-5}$, and weight decay of $10^{-2}$. Each optimizer update uses one frame. Each epoch visits all positive training recordings and 30 randomly sampled negative recordings, with up to eight frames from each. The teacher tolerance is $\epsilon=2\times10^{-3}$. Decoder logits are upsampled bilinearly from $128\times128$ to $512\times512$ before the loss, the soft Dice loss uses a smoothing constant of one, and the BCE, Dice, and IoU terms have equal weights.

\subsubsection{Inference Settings}
The evidence map is resampled to the input grid using trilinear interpolation, with $\tau=0.5$ and a Gaussian scale of 4 pixels. Up to $N_p=5$ peaks are taken with a non-maximum-suppression radius of 16 pixels, and the track margin is $\mu=0.2$. The evidence region uses $\delta_e=0.5$ applied directly to $A_{t^\star}$. Decoder and propagation logits are binarized at zero, and both gates use $\gamma=0.5$.

\subsubsection{Checkpoint Selection and Reproducibility}
Checkpoints are selected on the SUN-SEG validation split with the complete inference pipeline, including both gates. Each candidate is scored by an estimate of the reported all-frame Dice, $0.618\,D_{+}+0.382\,(1-\mathrm{FP})$ computed on validation data, where the weights are the shares of positive and negative frames in the reported evaluation set and FP is expressed as a fraction. Head epochs in the top 10\% by validation AUROC are candidates (ties: higher AUROC, then lower epoch). Because decoder selection requires a head, a provisional head is selected with the pretrained decoder (epoch 24), the decoder is then selected among epochs $\{4,8,12,16,20\}$ (epoch 4), and the final head is re-selected with that decoder (epoch 24).

All experiments are conducted on an NVIDIA A100 GPU
with a fixed random seed of 42. We use MedSAM2 at
commit \texttt{332f30d}. Embeddings are cached in half
precision during training, and inference is performed
using bfloat16 mixed precision. Despite using identical
code and checkpoints, validation Dice scores differed
by up to approximately 0.01 across GPU types.
To ensure consistent comparisons, all reported results
are obtained using the same GPU type.

\subsection{Main Comparison}

\begin{table}[!t]
\centering
\caption{Performance comparison across datasets (\%).
LDPolypVideo reports Box Dice, CVC-ClinicDB reports
pixel-level Dice, SUN-SEG reports all-frame Dice
on the combined validation and test sets, and PolypGen
reports all-frame Dice over lesion-positive and
negative-only sequences.
Bold indicates the highest value in each column.}
\label{tab:main_comparison}
\footnotesize
\setlength{\tabcolsep}{4pt}
\begin{tabular}{lcccc}
\toprule
Model &
\shortstack{LDPolypVideo\\Test: Box Dice} &
\shortstack{CVC-ClinicDB\\Dice} &
\shortstack{SUN-SEG\\Dice} &
\shortstack{PolypGen\\Dice} \\
\midrule
Slow R50       & 10.43 & 34.87 & 13.37 & 15.10 \\
X3D-M          & 10.49 & 32.68 & 10.13 & 12.93 \\
SlowFast R50   & 8.58  & 27.37 & 13.08 & 15.86 \\
R3D-18         & 10.11 & 26.55 & 14.52 & 7.71  \\
R(2+1)D-18     & 11.11 & 22.64 & 12.52 & 9.34  \\
WSPolypNet     & 35.28 & 80.44 & 39.77 & 44.47 \\
\ours{}        & \textbf{51.60} & \textbf{83.03} &
                 \textbf{78.76} & \textbf{69.91} \\
\bottomrule
\end{tabular}
\end{table}

Table~\ref{tab:main_comparison} compares \ours{} with the baselines. On CVC-ClinicDB, which contains only lesion-positive frames, \ours{} reaches a Dice of 83.03\%. On SUN-SEG, it reaches an all-frame Dice of 78.76\% on the combined validation and test sets, a Dice of 70.37\% on lesion-positive frames, and a Dice of 68.68\% on the test partition alone, which contains no negative clips. All SUN-SEG results in Table~\ref{tab:main_comparison} use the same evaluated frame set and frame-level Dice calculation protocol.

On LDPolypVideo, \ours{} reaches a Box Dice of 51.60\%
on the 514 box-annotated frames. Furthermore, 85.2\%
of the 61 negative videos exceed the 0.5 recording
threshold, compared with 13.7\% on SUN-SEG. The
recording-level AUROC also decreases from 0.964 to
0.773, suggesting limited generalization of the
evidence head to LDPolypVideo. On PolypGen, \ours{} reaches a Dice of 69.91\%, computed over all 6,500 frames of the 23 lesion-positive and 23 negative-only sequences. Because 4,275 of these frames come from negative-only sequences, where an empty prediction receives a Dice of one, this value reflects both lesion segmentation and false-positive suppression and is not directly comparable to the lesion-positive Dice on CVC-ClinicDB.

\begin{figure*}[!t]
    \centering
    \includegraphics[width=\textwidth]{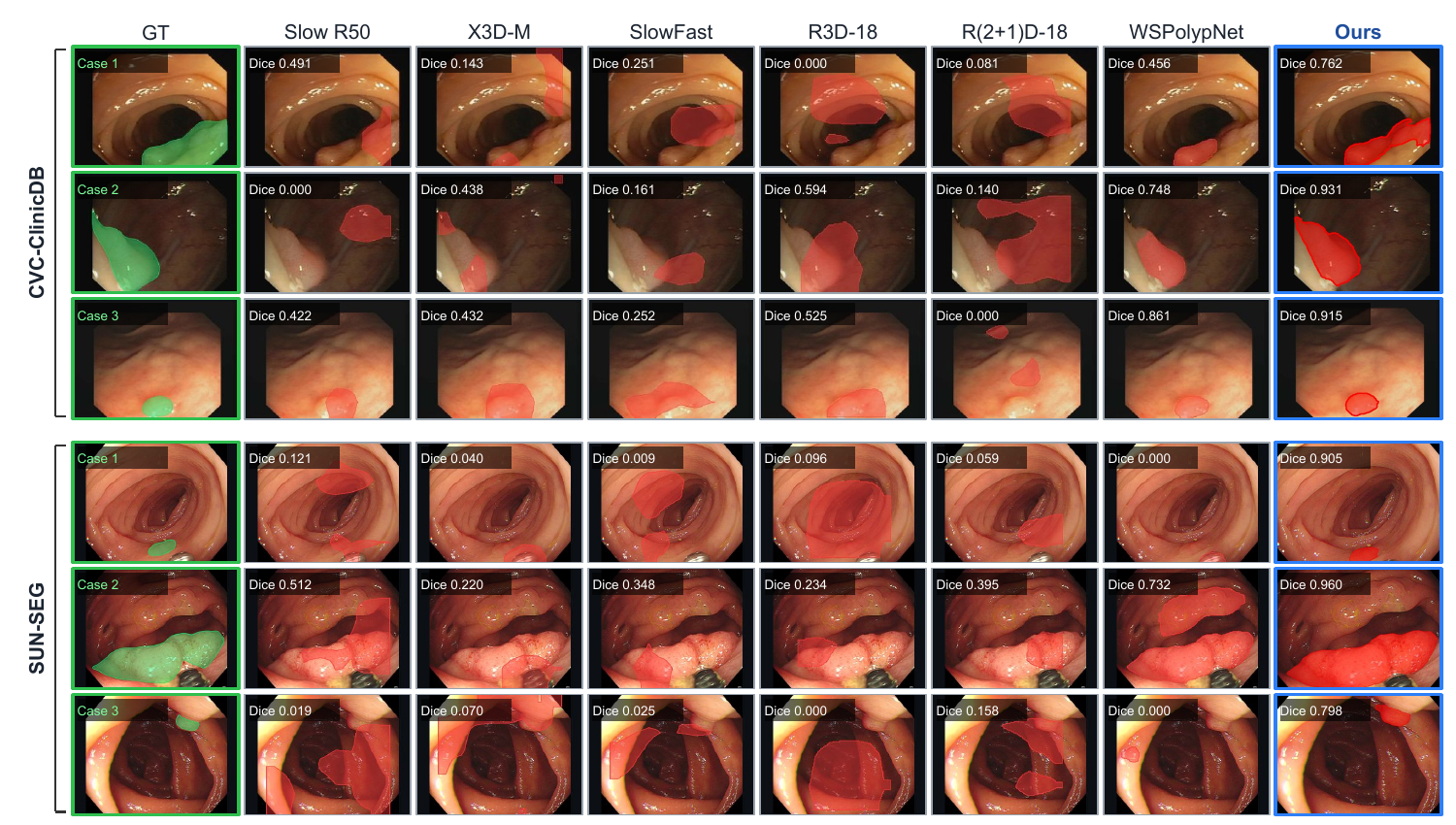}
    \caption{Selected qualitative comparisons of polyp segmentation on CVC-ClinicDB (top three rows) and SUN-SEG (bottom three rows). Each row shows the same annotated frame across methods. Ground-truth masks are overlaid in green, and predicted masks are overlaid in red. Values in the prediction panels indicate the corresponding frame-level Dice coefficient on a scale from 0 to 1. SlowFast denotes SlowFast R50, and Ours denotes \ours{}. These examples illustrate differences in localization and mask delineation rather than dataset-wide performance.}
    \label{fig:qualitative_comparison}
\end{figure*}

Qualitative comparisons on CVC-ClinicDB and SUN-SEG are presented in Fig.~\ref{fig:qualitative_comparison}. In the selected examples, \ours{} produces masks that more closely align with the annotated polyp regions, whereas several baselines show incomplete lesion coverage or predictions extending into surrounding tissue. These examples illustrate differences in spatial localization and mask delineation; dataset-level performance is summarized in Table~\ref{tab:main_comparison}.

\subsection{Ablation Study}
\label{sec:ablation}

We ablate evidence learning, pooling, decoder adaptation, temporal
propagation, and evidence gating. The SUN-SEG evaluation combines
validation and test frames: 1,189 lesion-positive frames and 734
lesion-negative frames from validation clips spanning three
examinations. We report Dice over
all 1,923 frames ($D_{\mathrm{all}}$), lesion-positive Dice ($D_+$),
and the percentage of negative frames with non-empty predictions (FP).
Empty-reference Dice is one for empty predictions and zero otherwise.
Each variant is trained with one seed.

Score-head comparisons use a fixed decoder and inference procedure;
decoder comparisons use the full-model head. For each variant,
checkpoints are selected using validation data: head epochs in the
top 10\% by AUROC are ranked by
$0.618D_{+,\mathrm{val}}+0.382(1-\mathrm{FP}_{\mathrm{val}})$,
and decoder epochs $\{4,8,12,16,20\}$ use the same score.
The weights follow positive/negative frame proportions in the
combined reporting set. Selection proceeds from an initial head
paired with the pretrained decoder, through decoder adaptation, to
final head selection; the full-model head and decoder are from epochs
24 and 4, respectively.
Although test frames are excluded from checkpoint ranking, test-set
observations informed some component choices during development.
Because the reported aggregate also includes validation frames,
these results are exploratory comparisons rather than independent
held-out estimates.

\begin{table*}[!t]
\centering
\caption{Score-head ablations on the combined SUN-SEG
validation and test sets. Dice and FP are percentages;
AUROC is unitless. $D_+^{\mathrm{ungated}}$ denotes
lesion-positive Dice before evidence gating.
Bold indicates the highest $D_{\mathrm{all}}$
within each block.}
\label{tab:ablation_evidence}
\small
\setlength{\tabcolsep}{7pt}
\begin{tabular}{lrrrrrr}
\toprule
Setting & $D_+$ & Positive IoU & $D_{\mathrm{all}}$ & FP $\downarrow$ & AUROC & $D_+^{\mathrm{ungated}}$\\
\midrule
MIL only & 62.68 & 55.90 & 75.99 & 2.5 & 0.958 & 67.52\\
MIL + spatial supervision & 70.19 & 63.73 & 77.62 & 10.4 & 0.965 & 76.22\\
Full: + confuser loss & 70.37 & 63.84 & \textbf{78.76} & 7.6 & 0.964 & 77.00\\
\midrule
Mean pooling & 51.03 & 46.58 & 68.63 & 2.9 & 0.920 & 71.13\\
Max pooling & 63.13 & 57.50 & 74.81 & 6.3 & 0.977 & 76.91\\
Top-$k$ pooling ($\rho=0.05$) & 70.37 & 63.84 & \textbf{78.76} & 7.6 & 0.964 & 77.00\\
\midrule
Without embedding dropout & 70.23 & 63.74 & 75.41 & 16.2 & 0.961 & 76.38\\
With embedding dropout ($p=0.1$) & 70.37 & 63.84 & \textbf{78.76} & 7.6 & 0.964 & 77.00\\
\bottomrule
\end{tabular}
\end{table*}

\subsubsection{Evidence Learning and Pooling}
Table~\ref{tab:ablation_evidence} compares spatial supervision,
confuser penalization, pooling, and embedding dropout. The MIL-only
variant removes both positive-video proposal targets and negative-video
background targets; their separate contributions therefore remain
unresolved. Spatial supervision increases ungated $D_+$ from 67.52\%
to 76.22\%, but also raises FP from 2.5\% to 10.4\%. Adding the
confuser penalty reduces FP to 7.6\% with little change in gated
$D_+$ (70.19\% versus 70.37\%).

Top-$k$ pooling improves $D_{\mathrm{all}}$ over mean and max pooling
by 10.13 and 3.95 percentage points (pp), respectively. Although max
pooling has higher recording-level AUROC (0.977 versus 0.964), it
accepts more negative clips at the 0.5 threshold (26.0\% versus
13.7\%). At this threshold, mean pooling accepts 67.9\% of positive
clips, compared with 93.4\% for top-$k$.
The Dice advantage of top-$k$ thus reflects the complete
inference pipeline rather than uniformly better classification.
Embedding dropout decreases FP from 16.2\% to 7.6\% with comparable
$D_+$. Top-$k$ aggregation is designed for sparse lesion evidence,
but these comparisons do not directly test performance as lesion
occupancy decreases.

\begin{table}[!t]
\centering
\caption{Decoder and propagation ablations after
evidence gating. All results are Dice (\%).
SUN-SEG uses combined validation and test data,
whereas CVC-ClinicDB reports lesion-positive Dice.}
\label{tab:ablation_decoder}
\footnotesize
\setlength{\tabcolsep}{4pt}
\begin{tabular}{lrrr}
\toprule
Setting & SUN $D_+$ & SUN $D_{\mathrm{all}}$ & CVC\\
\midrule
Full model & 70.37 & 78.76 & 83.03\\
Pretrained decoder & 66.38 & 76.30 & 83.10\\
Without decoder Dice loss & 68.29 & 78.05 & 83.94\\
Cell-level teacher & 66.34 & 76.28 & 78.77\\
\midrule
Frame-wise inference & 67.05 & 76.51 & 81.73\\
\bottomrule
\end{tabular}
\end{table}

\subsubsection{Decoder Adaptation}
Decoder adaptation increases SUN-SEG $D_{\mathrm{all}}$ from 76.30\%
to 78.76\%, but not CVC-ClinicDB Dice (83.10\% versus 83.03\%;
Table~\ref{tab:ablation_decoder}). Replacing pixel-resolution
teachers with cell-level targets decreases SUN-SEG $D_+$ from 70.37\%
to 66.34\% and CVC Dice from 83.03\% to 78.77\%, accompanied by lower
SUN-SEG precision (77.2\% to 65.9\%) and higher recall (67.9\% to
72.1\%), both frame-averaged over lesion-positive frames after evidence gating. Removing decoder Dice loss slightly lowers SUN-SEG
$D_{\mathrm{all}}$ (78.76\% to 78.05\%), but improves CVC Dice
(83.03\% to 83.94\%). Thus, the combined decoder loss is not
consistently superior across datasets.

\begin{table}[!t]
\centering
\caption{Frame-wise prompt perturbation without propagation or
evidence gates. Values are lesion-positive Dice (\%). PT and AD
denote pretrained and adapted decoders. Reference-mask-derived
points are used only for this diagnostic evaluation.}
\label{tab:ablation_prompt}
\footnotesize
\setlength{\tabcolsep}{5pt}
\begin{tabular}{llrrrr}
\toprule
\multicolumn{6}{l}{(a) Native-image displacement (eight directions)}\\
Dataset & Decoder & 0 px & 5 px & 10 px & 20 px\\
\midrule
SUN-SEG & PT & 73.45 & 73.41 & 73.39 & 73.41\\
 & AD & 80.95 & 80.97 & 80.98 & 80.99\\
CVC-ClinicDB & PT & 85.53 & 85.54 & 85.59 & 85.27\\
 & AD & 87.22 & 87.18 & 87.07 & 86.78\\
\midrule
\multicolumn{6}{l}{(b) Relative displacement toward the lesion boundary}\\
Dataset & Decoder & 0\% & 50\% & 75\% & 90\%\\
\midrule
SUN-SEG & PT & 73.45 & 72.38 & 70.27 & 67.33\\
 & AD & 80.95 & 80.90 & 80.55 & 79.96\\
CVC-ClinicDB & PT & 85.53 & 85.83 & 85.85 & 85.22\\
 & AD & 87.22 & 87.18 & 87.00 & 86.82\\
\bottomrule
\end{tabular}
\end{table}

\subsubsection{Prompt Perturbation}
Table~\ref{tab:ablation_prompt} probes both decoders with identical
reference-mask-derived points, displaced from each lesion's innermost
point; these annotations are used only for evaluation. Fixed shifts
up to 20 pixels have little effect. At 90\% of the distance toward
the boundary, SUN-SEG Dice drops from 73.45\% to 67.33\% for the
pretrained decoder, versus 80.95\% to 79.96\% for the adapted decoder.
This supports robustness to the tested within-lesion prompts, but not
to off-object prompts or automatically selected seed errors.
The diagnostic also does not isolate random-point training from other
decoder-adaptation choices.

\begin{table}[!t]
\centering
\caption{Evidence-gate ablation on combined SUN-SEG validation and
test data. Dice and negative-frame FP are percentages. Both
thresholds are fixed at 0.5.}
\label{tab:ablation_gates}
\small
\setlength{\tabcolsep}{7pt}
\begin{tabular}{lrrr}
\toprule
Gates & $D_+$ & FP $\downarrow$ & $D_{\mathrm{all}}$\\
\midrule
None & 77.00 & 80.1 & 55.20\\
Recording only & 73.37 & 11.9 & 79.01\\
Frame only & 73.18 & 36.0 & 69.69\\
Both (full model) & 70.37 & 7.6 & 78.76\\
\bottomrule
\end{tabular}
\end{table}

\subsubsection{Propagation and Evidence Gates}
\label{sec:abl_gates}
Compared with independent frame-wise inference, temporal propagation
improves ungated positive Dice on SUN-SEG (72.45\% to 77.00\%) and
CVC-ClinicDB (81.89\% to 83.19\%), and SUN-SEG gated
$D_{\mathrm{all}}$ (76.51\% to 78.76\%;
Table~\ref{tab:ablation_decoder}). This does not isolate the effect
of bidirectionality from propagation itself.

Without gates, negative-frame FP is 80.1\%
(Table~\ref{tab:ablation_gates}). Recording-level gating reduces FP
to 11.9\% while decreasing $D_+$ from 77.00\% to 73.37\%; adding the
frame gate further reduces FP to 7.6\% and $D_+$ to 70.37\%.
The recording gate also rejects 6.6\% of positive clips.
Recording-only gating yields marginally higher $D_{\mathrm{all}}$
than both gates (79.01\% versus 78.76\%). The two gates therefore
favor false-positive suppression over maximal aggregate Dice.

\subsubsection{Uncertainty and Scope}
Paired bootstrapping (10,000 resamples), clustered by case for
SUN-SEG (80 cases) and by video for CVC-ClinicDB, yields 95\%
intervals for the change in SUN-SEG $D_{\mathrm{all}}$ versus the
full model that exclude zero for mean pooling ($[-19.9,-4.4]$ pp),
max pooling ($[-7.6,-1.7]$ pp), the pretrained decoder
($[-4.5,-1.2]$ pp), cell-level teachers ($[-4.4,-1.3]$ pp), and frame-wise
inference ($[-3.9,-1.2]$ pp). Intervals include zero for MIL only
($[-9.1,1.6]$ pp), removal of confuser loss ($[-2.8,0.3]$ pp), dropout
($[-7.7,0.2]$ pp), decoder Dice loss ($[-2.4,0.4]$ pp), and
recording-only gating ($[-1.4,3.0]$ pp). These intervals do not capture
training-seed variation or potential test-informed selection bias.
The limited negative examinations and the absence of dense long-form
pixel labels also preclude strong claims about negative-video
generalization or improvements at decreasing lesion occupancy.

\section{Conclusion}
We presented VLPolypSeg, a video-level weakly supervised framework for polyp segmentation in colonoscopy videos. By integrating spatiotemporal multiple-instance learning, proposal-based spatial supervision, mask decoder adaptation, and evidence-guided temporal propagation, the proposed framework addresses temporal and spatial ambiguity without task-specific spatial annotations during parameter optimization. VLPolypSeg achieved Dice scores of 78.76\% on the combined SUN-SEG validation and test sets and 83.03\% on CVC-ClinicDB, supporting the feasibility of recording-level supervision for video polyp segmentation. However, limited generalization to negative recordings across datasets and the lack of fully independent evaluation remain important limitations. Future work will focus on improving cross-dataset generalization and validating the framework on independent, densely annotated colonoscopy recordings.

\section*{Acknowledgments}

This work was supported by IITP grants funded by MSIT
(IITP-2023-RS-2023-00256081 and RS-2026-25549926) and
the ANCHOR Program funded by MOE and the Seoul
Metropolitan Government (2026-ANCHOR-01-110),
Republic of Korea.

The initial drafts of most sections of this manuscript
were written by the authors. OpenAI's ChatGPT was used
to refine the academic writing, improve clarity and
coherence, and elaborate technical explanations throughout
the manuscript. The authors reviewed and verified the
AI-assisted content and take full responsibility for
the final manuscript.

\bibliographystyle{IEEEtran}
\section*{REFERENCES}
\bibliography{references}

\end{document}